\documentclass[10pt,twocolumn,letterpaper]{article}

\usepackage{cvpr}              

\usepackage{graphicx}
\usepackage{subcaption}
\usepackage{multirow}
\usepackage{algorithm}
\usepackage{algpseudocode}
\usepackage{threeparttable}
\usepackage{float}

\usepackage{multirow}
\usepackage{threeparttable}

\definecolor{cvprblue}{rgb}{0.21,0.49,0.74}
\usepackage[pagebackref,breaklinks,colorlinks,allcolors=cvprblue]{hyperref}

\def\paperID{32236} 
\def\confName{CVPR}
\def\confYear{2027}

\title{PHAME: Polar Hierarchical Adaptive Multi-task Encoder for Joint 3D Detection and Occupancy Prediction}

\author{
	Yong~Du$^{1}$\thanks{Corresponding author.~Email: yong.du@outlook.com},
	Jiacheng~Gu$^{1,2}$\thanks{Work done while interning at \textbf{AICC}.},   
	Ying~Wang$^1$,
	Ming~Lin$^1$ \\
	$^1$Automotive Intelligence and Control of China Co., Ltd. (AICC)\\
	$^2$School of Computer Science, Beijing Institute of Technology\\
	{\tt\small \{duyong,~wangying,~linming\}@china-aicc.cn,~gujiacheng@bit.edu.cn}
}

\begin{document}
\maketitle
\begin{abstract}
Bird’s-eye view (BEV) representation has become the dominant paradigm for multimodal autonomous driving perception, enabling cross-sensor alignment and dense shared feature learning. However, depth estimation errors, calibration biases, and ego-motion distortions cause cross-modal BEV misalignment and degrade fusion performance. To address this geometric misalignment, we propose PHAME, a three-stage pipeline. At the pre-fusion stage, estimated visual depth is adaptively fused with sparse LiDAR priors, and vision–LiDAR temporal receptive windows are aligned to alleviate geometric inconsistency. At the fusion stage, a multi-scale hierarchical multimodal fusion module with polar adaptive Gaussian-weighted sampling mitigates cross-modal misalignment. At the task stage, PHAME supports joint 3D detection and occupancy (OCC) prediction: inter-task feature disentanglement stabilizes joint optimization, and a multi-scale cross-attention two-stage detector boosts recall via motion-compensated historical proposals. Evaluations on nuScenes show that PHAME outperforms recent single- and multi-task baselines on both tasks under comparable or weaker settings. With a stronger LiDAR backbone, PHAME delivers state-of-the-art-level performance on both tasks with lower BEV grid resolution. Furthermore, it holds engineering potential for pruning into a lightweight fully-convolutional variant, with anticipated negligible performance drop and promising cross-hardware adaptability for onboard deployment.

\end{abstract}    
\section{Introduction}
\label{sec:intro}

\begin{figure}[h] 
	\centering
	\includegraphics[width=0.48\textwidth]{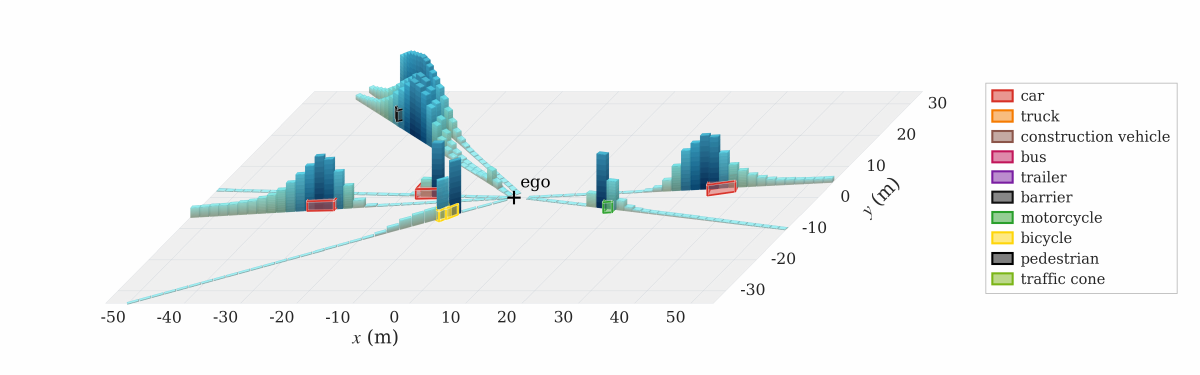} 
	\caption{Visualization of ray-wise estimated visual depth distribution. The estimated depth distribution along each ray cast from the camera optical center to a target point exhibits an approximately Gaussian-like profile.}
	\label{fig:visual_depth_estimation}
\end{figure}

Real-time scene understanding is essential for intelligent vehicles, providing critical cues for downstream planning and decision-making in both modular perception and end-to-end autonomous systems. Vision-only pipelines~\cite{arXiv2021BEVDet,arXivBEVDet4D,AAAI2022BEVDepth,ECCV2022BEVFormer,ICCV2023StreamPETR,PAMI2024FastBEV,arXiv2026FastBEV++} are cost-effective yet suffer from depth ambiguity and degraded reliability under adverse lighting and weather conditions. In contrast, LiDAR-only approaches~\cite{CVPR2016PointNet,CVPR2017VoxelNet,CVPR2019PointPillars,CVPR2021CenterPoint,ECCV2022PillarNet,CVPR2023DSVT,CVPR2023VoxelNeXt,ICRA2023LiDARFormer} yield precise geometric measurements, yet are limited by sparse point clouds and the absence of fine visual texture; they are also vulnerable to airborne particulates such as dust and haze, and often struggle to distinguish objects with similar geometric profiles.
To exploit complementary cross-modality properties and mitigate single-modality perception limitations, multimodal fusion has been extensively investigated. Existing designs can be categorized into dense BEV feature frameworks~\cite{ICRA2022BEVFusion-MIT,arXiv2024SimpleBEV,ECCV2025GraphBEV,ICCV2025MambaFusion,arXiv2026Co-Fusion4D} and instance-level cross-modal fusion architectures~\cite{CVPR2022TransFusion,ECCV2024SparseLIF,arXiv2025ContrastAlign,PAMI2026MV2DFusion}. Dense BEV fusion benefits from explicit spatial alignment and stable fully-convolutional training, though its computational cost scales with BEV grid spatial extent. Instance-level fusion establishes cross-modal correspondence via sparse physical sampling to cut memory and computation overhead. Nevertheless, instance misalignment impairs convergence and training stability, and elaborate sampling pipelines complicate practical onboard deployment.

Autonomous driving requires multiple concurrent perception tasks, including sparse 3D detection and dense OCC prediction. Deploying independent single-task models in parallel creates severe resource contention under limited onboard memory and bandwidth, degrading system throughput. Dense BEV feature fusion naturally yields shared representations compatible with multiple task heads to alleviate this burden. Nevertheless, image-to-BEV projection heavily relies on depth estimation. Depth errors introduce ray-wise spatial offsets along camera viewing rays (Fig.~\ref{fig:visual_depth_estimation}), while calibration drift, temporal receptive window misalignment and ego-motion distortion further compound cross-modal alignment errors and corrupt fused features. Joint optimization for sparse detection and dense OCC may additionally introduce latent feature interference, complicating the training of shared representations.

To address these geometric misalignment challenges, this work presents PHAME, a three-stage pipeline across pre-fusion, fusion and task levels. At the pre-fusion stage, adaptive vision–LiDAR depth fusion improves dense depth accuracy and alignment quality, with temporal receptive windows aligned across camera and LiDAR streams. At the fusion stage, motivated by the diminished adverse impact of misalignment offsets after BEV downsampling, a multi-scale hierarchical multimodal fusion module is devised: ray-wise depth distributions are modeled as Gaussian kernels, and a polar-coordinate adaptive Gaussian-weighted sampler adapts to per-ray patterns. At the task stage, a unified model is built for joint 3D detection and OCC prediction: its two-stage detector generates initial proposals via CenterHead~\cite{CVPR2021CenterPoint} and boosts recall with motion-compensated historical detections, while inter-task feature disentanglement stabilizes joint optimization and mitigates mutual feature interference. Evaluations on nuScenes show PHAME outperforms recent single- and multi-task baselines under comparable settings; with a stronger LiDAR backbone, it delivers state-of-the-art-level performance on both tasks.


Our main contributions are summarized as follows. First, we propose an adaptive vision–LiDAR depth fusion module for high-quality depth estimation, paired with temporal receptive window alignment to alleviate cross-modal geometric inconsistency. Second, to address BEV downsampling-induced cross-modal misalignment, we design a multi-scale hierarchical multimodal fusion framework with polar-adaptive Gaussian-weighted sampling and aggregation (PAGWSA) to mitigate feature misalignment. Third, we build a unified joint 3D detection and OCC prediction pipeline: motion-compensated two-stage refinement boosts proposal recall, and inter-task feature disentanglement mitigates interference to stabilize joint optimization. Finally, experiments verify substantial performance gains of the proposed method. Supported by experimental and ablation results, the architecture holds potential for pruning into a lightweight fully-convolutional variant via non-fully-to-fully convolutional backbone replacement, with anticipated negligible performance drop and promising cross-hardware adaptability for onboard deployment.

The rest of this paper is organized as follows. Section 2 reviews related work on single- and multimodal perception approaches. Section 3 details our overall framework and each module. Section 4 presents experimental results and analysis. Section 5 concludes the paper.


\begin{figure*}[ht] 
	\centering
	\includegraphics[width=0.98\linewidth]{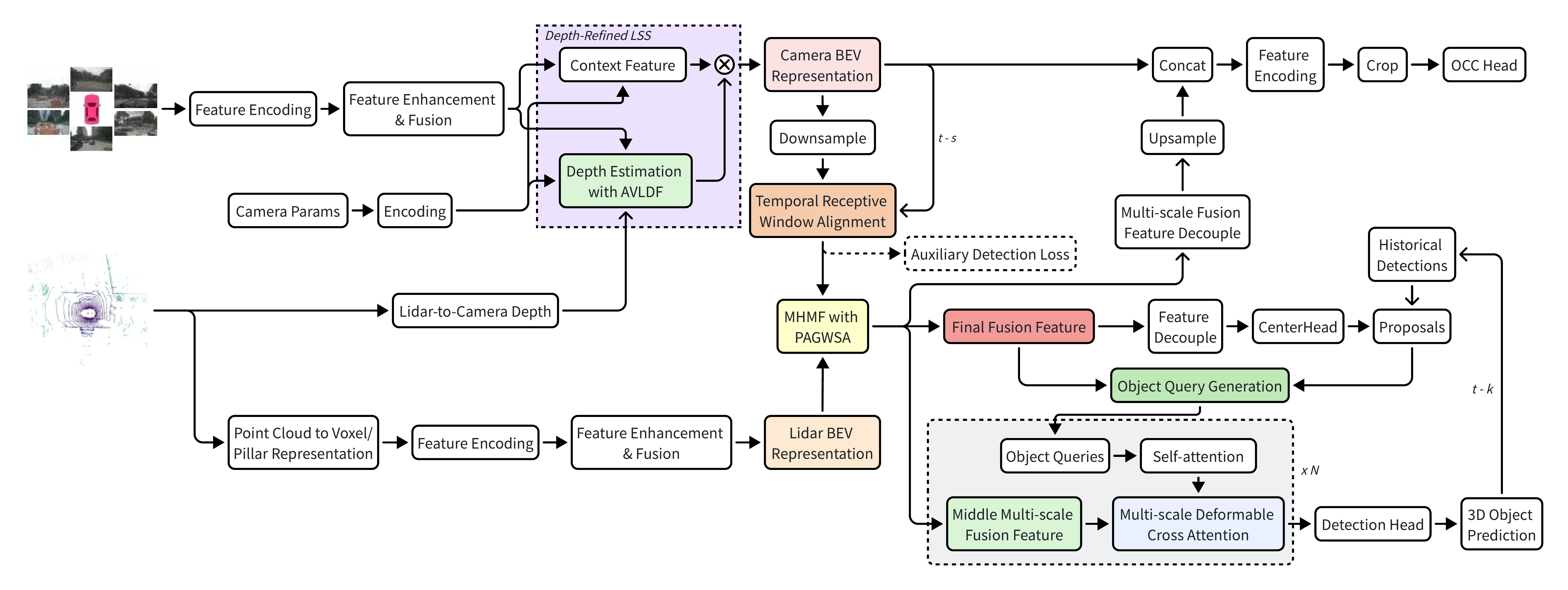} 
	\caption{Overview of the proposed architecture. Our AVLDF module, embedded in Depth-Refined LSS, refines depth estimation using sparse LiDAR priors to improve the accuracy of projecting perspective visual features into BEV space. Temporal receptive windows for vision and LiDAR are aligned by warping historical visual BEV features to the current frame. Synchronized multimodal features are fused by the PAGWSA-augmented MHMF module for joint 3D detection and OCC prediction. Motion-compensated historical outputs improve two-stage proposal recall, while inter-task feature disentanglement mitigates multi-task optimization conflicts.}
	\label{fig:framework}
\end{figure*}

\section{Related Work}
\label{sec:related_work}

In this section, we review representative 3D perception methods for autonomous driving closely related to our work, covering single-modal and multimodal designs for both single-task and multi-task scenarios.

\textbf{Single-modal approaches.}
Single-modal methods include camera-only and LiDAR-based pipelines. Camera-only 3D perception falls into forward lifting and backward projection. Pioneered by LSS~\cite{ECCV2020LSS}, forward lifting inspires depth-aware 3D detection (BEVDet, BEVDet4D, BEVDepth~\cite{arXiv2021BEVDet,arXivBEVDet4D,AAAI2022BEVDepth}) and OCC prediction (ALOcc~\cite{ICCV2025ALOcc}) pipelines; lookup-table-based Fast-BEV~\cite{PAMI2024FastBEV} skips explicit depth estimation for better deployability. Backward projection originates from BEVFormer~\cite{ECCV2022BEVFormer} with attention-based view transformation and temporal fusion: grid BEV queries aggregate multi-camera features via spatial deformable cross-attention and temporal context via temporal self-attention. PETR~\cite{ECCV2022PETR}/StreamPETR~\cite{ICCV2023StreamPETR} adopt sparse object queries with 3D coordinate position embeddings, and Sparse4D~\cite{PAMI2026Sparse4D} adds 4D keypoint-conditioned deformable sampling. Vision-only multi-task frameworks~\cite{CVPR2023UniAD,ICCV2025MAESTRO} jointly predict 3D boxes and OCC, but sparse-dense interference hinders joint optimization. LiDAR-based methods rely on voxel/pillar encoding: VoxelNet~\cite{CVPR2017VoxelNet} proposes voxel feature encoding; SECOND~\cite{Sensors2018SECOND} accelerates inference via sparse 3D convolutions; PointPillars~\cite{CVPR2019PointPillars} enables efficient BEV detection via pillar representations; CenterPoint~\cite{CVPR2021CenterPoint} serves as a widely adopted BEV baseline. Recent advances explore sparse inference (SAFDNet~\cite{CVPR2024SAFDNet}), voxel Transformer modeling (DSVT~\cite{CVPR2023DSVT}), and LiDAR-only multi-task learning (LiDARFormer~\cite{ICRA2023LiDARFormer}).

\textbf{Multimodal approaches.}
Camera–LiDAR fusion dominates multimodal autonomous driving perception. BEVFusion~\cite{ICRA2022BEVFusion-MIT,NeurIPS2022BEVFusion-liang} establishes the standard dense BEV fusion pipeline, with BEVFusion4D~\cite{arXiv2023BEVfusion4D} extending it for temporal aggregation; TransFusion~\cite{CVPR2022TransFusion} aggregates image features via Transformer-based soft association under LiDAR query guidance, reducing projection error sensitivity. To mitigate cross-modal misalignment and optimize view transformation: GraphBEV~\cite{ECCV2025GraphBEV} uses graph-matched depth features with learnable offsets; ContrastAlign~\cite{arXiv2025ContrastAlign} aligns instance-level cross-modal features via contrastive learning; SimpleBEV~\cite{arXiv2024SimpleBEV} optimizes perspective-to-BEV transformation via two-stage cascaded depth estimation with LiDAR depth refinement; GAFusion~\cite{CVPR2024GAFusion} enhances cross-modal interaction via depth-aware learning under sparse depth/OCC supervision in a LiDAR-guided Transformer. Recent work further explores multi-dimensional optimizations: Co-Fusion4D~\cite{arXiv2026Co-Fusion4D} alleviates spatiotemporal inconsistency via cross-frame dual attention; MambaFusion~\cite{ICCV2025MambaFusion} leverages Mamba’s linear complexity for efficient long-range fusion; MV2DFusion~\cite{PAMI2026MV2DFusion} achieves instance-level fusion via separate 2D/3D query branches; SparseLIF~\cite{ECCV2024SparseLIF} bridges sparse-query detectors and dense BEV models; M3Net~\cite{AAAI2025M3Net} enables multimodal multi-task perception via joint detection/segmentation/OCC decoding with modality-adaptive BEV feature fusion. For OCC prediction, existing methods include camera-only and LiDAR-augmented pipelines: SDGOcc~\cite{CVPR2025SDGOCC} adopts semantic-depth-guided view transformation and fusion-driven active distillation; EFFOcc~\cite{IROS2025EffOCC} provides a lightweight fusion baseline with active learning to reduce annotation cost; DAOcc~\cite{TCSVT2025Daocc} introduces auxiliary detection supervision and BEV view-range expansion for better accuracy–latency trade-offs; HiPR~\cite{arXiv2026HiPR} proposes height-guided projection reparameterization with LiDAR height priors and progressive height conditioning strategy. Despite these advances, coupled spatiotemporal cross-modal misalignment and residual inter-task feature conflicts in multi-task settings remain under-addressed, motivating the proposed PHAME framework.

\section{Methodology}
\label{sec:methodology}

\subsection{Overall Framework}
Built upon vanilla BEVFusion~\cite{ICRA2022BEVFusion-MIT}, our model encodes multi-sweep LiDAR point clouds into BEV features. Projection geometry in the vision branch is refined by adaptively fusing predicted depth with sparse LiDAR depth priors, and temporal receptive windows of camera and LiDAR streams are synchronized before historical BEV feature aggregation. Synchronized bimodal BEV representations are fused via a multi-scale hierarchical fusion module with polar-coordinate adaptive Gaussian-weighted sampling. A multi-task head is adopted for joint 3D detection and OCC prediction. Proposal recall of the two-stage detector is improved using motion-compensated historical detections, while the OCC branch combines low-resolution multimodal BEV features and high-resolution camera BEV outputs for complementary visual cues. Joint optimization conflicts are alleviated via inter-task feature disentanglement. The full architecture is illustrated in Fig.~\ref{fig:framework}.

\subsection{Pre-Fusion Spatiotemporal Alignment}
\textbf{Adaptive Vision-LiDAR Depth Fusion (AVLDF).}
Following dense BEV paradigms~\cite{arXiv2023EA-LSS,arXiv2023BEVfusion4D,arXiv2024SimpleBEV,CVPR2024GAFusion,ECCV2025GraphBEV,ICCV2025ALOcc,arXiv2026Co-Fusion4D}, LSS is adopted to lift image features into BEV space. Sparse LiDAR depth priors are projected onto multi-view images and adaptively fused with dense predicted depths to reduce projection offsets. However, calibration drift, temporal misalignment, ego-motion distortion, and LiDAR noise impair point-image alignment, leading to inconsistencies between pixel-aligned LiDAR depth and image-derived depth. Unlike SimpleBEV~\cite{arXiv2024SimpleBEV}, which generates implicit dense depth and directly replaces depth values at LiDAR-projected pixels with sparse LiDAR measurements, our adaptive vision–LiDAR depth fusion mitigates such inconsistencies to enable robust cross-modal fusion.

\begin{figure}[h] 
	\centering
	\includegraphics[width=0.45\textwidth]{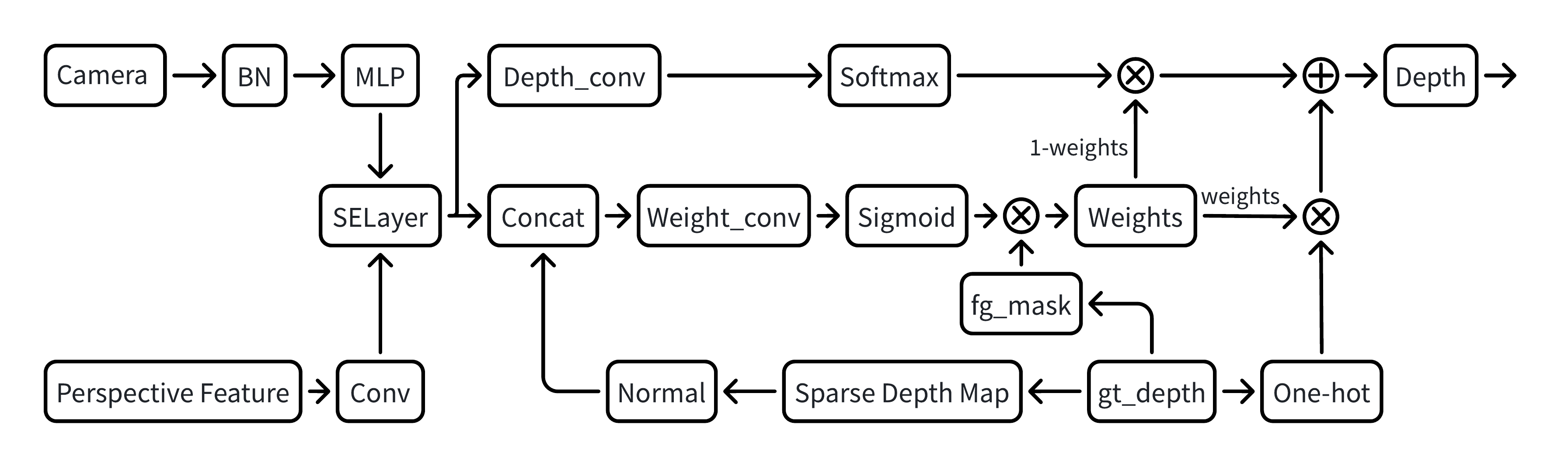} 
	\caption{Adaptive Vision-LiDAR Depth Fusion Module.}
	\label{fig:VisualLiDARDepthAdaptiveFusion}
\end{figure}

As shown in Fig.~\ref{fig:VisualLiDARDepthAdaptiveFusion}, camera intrinsics are embedded into perspective image features via an SELayer~\cite{ICCV2025ALOcc} to predict per-pixel depth distributions. With the sparse LiDAR depth map incorporated, fused depth probabilities are calculated by weighting visual depth distributions and those constructed from sparse LiDAR measurements. Given the image feature \(F_{\text{img}}\) and LiDAR depth map \(D_{\text{lid}}\), the weight assigned to the LiDAR-derived depth distribution is



\begin{equation} \small
	W_{lid} = M_{lid} \odot Sigmoid(Conv(Concat(F_{img}, D_{lid})))
	\label{equ:weight}
\end{equation}
where $M_{lid}$ denotes the sparse LiDAR point cloud mask in Fig.~\ref{fig:VisualLiDARDepthAdaptiveFusion}, and the $Conv$ and $Concat$ denote convolution and concatenation, respectively. $\odot$ denotes element-wise multiplication. Then the depth probability distribution derived from adaptive weighted fusion is
\begin{equation} \small
	P_{fusion} = (1-W_{lid})P_{vis} + W_{lid}P_{lid}
	\label{equ:depth_probability_adaptive_fusion}
\end{equation}
where the $P_{vis}$ and the $P_{lid}$ denote the predicted visual depth distribution and the sparse LiDAR point cloud depth distribution separately.

\textbf{Temporal Receptive Window Alignment (TRWA).}
Multi-sweep aggregation incorporates historical information into LiDAR BEV features. Following BEVDet4D~\cite{arXivBEVDet4D}, historical visual BEV features are warped to the current frame and fused with current features via concatenation-convolution. This temporal alignment aligns vision and LiDAR temporal receptive windows, mitigating pre-fusion cross-modal misalignment.

\subsection{Fusion-Level Spatial Alignment}
Given the inherent error sources discussed above, spatial misalignment between vision–LiDAR modalities inevitably arises during BEV-grid-based registration.
To mitigate the adverse impact of such cross-modal feature misalignment on the representational capacity of multimodal fused features, a multi-scale hierarchical multimodal fusion module is proposed. Adaptive Gaussian weighted sampling aggregation is adopted within this module to improve the robustness against inter-modal alignment deviations.

\begin{figure}[h] 
    \centering
    \includegraphics[width=0.45\textwidth]{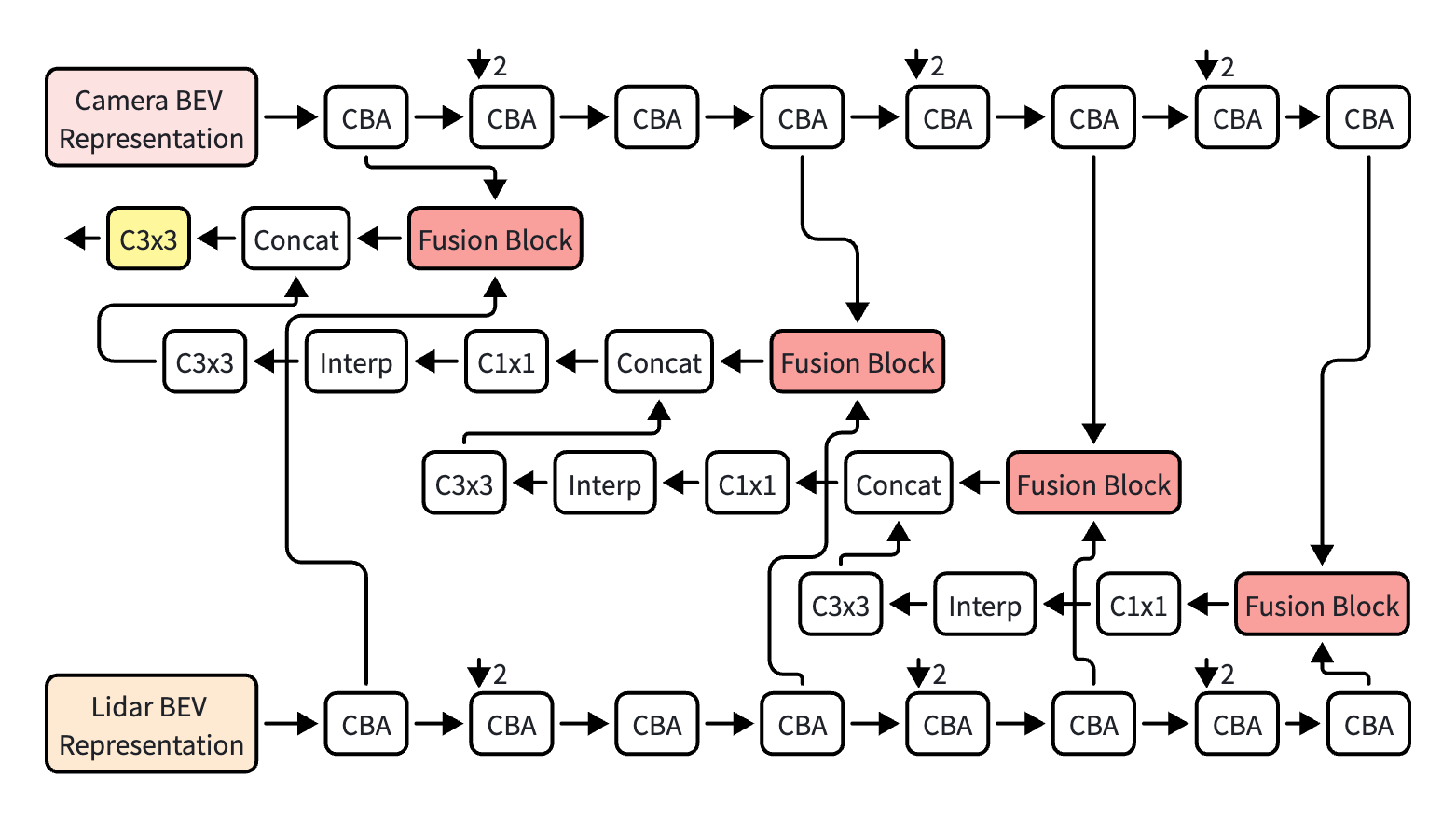} 
    \caption{Multiscale Hierarchical Multimodal Fusion Module. CBA, C1×1, C3×3, and Interp denote the Convolution + BatchNorm + Activation block, 1×1 convolution, 3×3 convolution, and bilinear interpolation, respectively. The fusion block can be either Concat or our proposed PAGWSA module.}
    \label{fig:mshmmfm}
\end{figure}

\textbf{\mbox{\fontsize{9.8pt}{10pt}\selectfont{Multiscale Hierarchical Multimodal Fusion (MHMF).}}}
A fixed physical offset induced by vision–LiDAR misalignment translates into a smaller pixel offset on coarse-scale BEV feature maps. Accordingly, the difficulty of aggregating misaligned cross-modal features within convolutional receptive fields is substantially reduced, enabling more effective multimodal fusion. As shown in Fig.~\ref{fig:mshmmfm}, vision–LiDAR BEV features in this module are first projected into a shared spatial dimension, followed by hierarchical multiscale encoding per modality. Features at each scale are fused independently, then upsampled layerwise from the coarsest scale and combined with higher-resolution feature maps. Finally, the fully fused cross-modal BEV representation is produced for downstream modules.


\begin{figure}[h] 
	\centering
	\includegraphics[width=0.45\textwidth]{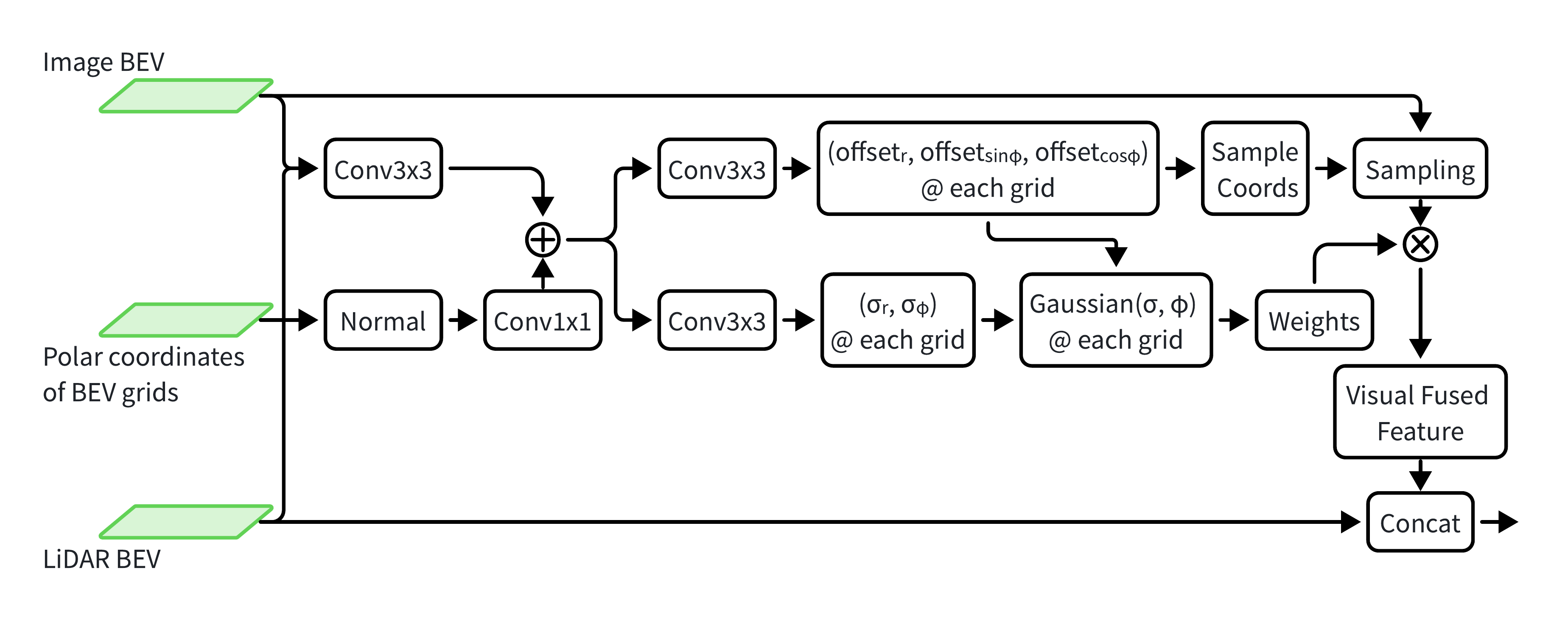} 
	\caption{Polar Adaptive Gaussian Weighted Sampling and Aggregation Module.}
	\label{fig:adaptive_gaussian_weighted_module}
\end{figure}

\textbf{Polar Adaptive Gaussian Weighted Sampling and Aggregation (PAGWSA).}
Visual depth errors lie along rays from the camera optical center to objects. When lifted to BEV via estimated depth, image features deviate from true target coordinates along these rays. Meanwhile, inherent errors cause angular misalignment between camera and LiDAR observation rays of the same target in a unified coordinate frame. Motivated by this phenomenon (Fig.~\ref{fig:visual_depth_estimation}), we propose the polar-coordinate PAGWSA module to mitigate radial and tangential misalignment in cross-modal fusion. Leveraging precise LiDAR BEV grid localization, each grid serves as a sampling center, and surrounding visual feature alignment uncertainty is modeled by an ego-centric polar 2D Gaussian kernel with diagonal covariance:

\begin{equation} \small
	\label{equ:2DGaussian}
	G(r,\phi) = \frac{1}{2\pi\sigma_r\sigma_\phi}
	\exp\!\left(
	-\left[
	\frac{(r-\mu_r)^2}{2\sigma_r^2}
	+
	\frac{(\phi-\mu_\phi)^2}{2\sigma_\phi^2}
	\right]
	\right)
\end{equation}
where r and \(\phi\) denote radial distance and polar angle in polar coordinates; \((\mu_r, \mu_\phi)\) is each LiDAR BEV grid center; \(\sigma_r\) and \(\sigma_\phi\) are grid-wise learned radial (m) and angular (rad) Gaussian kernel bandwidths. As shown in Fig.~\ref{fig:adaptive_gaussian_weighted_module}, for each LiDAR BEV grid centered at \((r_i, \phi_j)\), the network jointly regresses \((\sigma_r, \sigma_\phi)\) and K sampling offsets \((\Delta r_{ik}, \Delta \phi_{jk})\). Visual features are sampled at offset-adjusted coordinates and weighted by the learned Gaussian kernels, enabling adaptive alignment and fusion of neighboring visual features per grid. The fused visual representation is

\begin{equation} \small
	\label{equ:fused_visual_feature}
	F_{vis} = \frac{1}{K}{\sum_{0}^{K-1}{G(r_k,  {\phi}_k)*B_{img}(r_{k}, {\phi}_k)}}
\end{equation}
where \(B_{\text{img}}\) denotes the camera BEV representation, and \((r_k, \phi_k)\) is the coordinate pair of the k-th sampling point, given by \((r_i+\Delta r_{ik}, \phi_j+\Delta \phi_{jk})\). Given the LiDAR BEV representation \(B_{\text{lid}}\), the fused multimodal representation is
\begin{equation} \small
	\label{equ:fused_multimodal_feature}
	F_{fused} = Concat(B_{lid}, F_{vis})
\end{equation}
This PAGWSA module can be seamlessly integrated into the MHMF architecture.


\begin{table*}[ht] \footnotesize
	\caption{Detection results on the nuScenes validation set. All models are evaluated without TTA or model ensembles. Abbreviations: Image B.B. (image backbone), LiDAR B.B. (LiDAR backbone), Img. I.S. (input size), LiDAR V.R. (voxel resolution), BEV G.R. (grid resolution). For consistent hardware benchmarking, all open-source models are profiled from public code on an NVIDIA H20 GPU (batch size = 1, single GPU, averaged over 500 test runs); parameter counts include LiDAR voxel encoding. For PHAME, Row 1 corresponds to the model with the second-stage detector removed post-training, and Row 2 is the full model. Metrics for M3Net and PHAME are measured under joint detection–OCC settings; other methods are evaluated for detection only.}
	\label{tab:det_compare_results}
	\centering 							
	\setlength{\tabcolsep}{5pt}
	\begin{tabular}{|c|c|c|c|c|c|c|c|c|c|c|} 			
		\hline								
		\multicolumn{1}{|c|}{\multirow{2}{*}{Method}} &
		\multicolumn{1}{c|}{\multirow{2}{*}{Image B.B.}} &
		\multicolumn{1}{c|}{\multirow{2}{*}{LiDAR B.B.}} &
		\multicolumn{1}{c|}{\multirow{2}{*}{Img. I.S.}} &
		\multicolumn{1}{c|}{\multirow{2}{*}{LiDAR V.R.}} &
		\multicolumn{1}{c|}{\multirow{2}{*}{BEV G.R.}} &
		\multicolumn{2}{c|}{Val}  &
		\multicolumn{1}{|c|}{Params}  &
		\multicolumn{1}{|c|}{MACs}  &
		\multicolumn{1}{|c|}{Eff.}   \\
		\cline{7-8}
		\multicolumn{1}{|c|}{} & \multicolumn{1}{|c|}{} & \multicolumn{1}{|c|}{} & \multicolumn{1}{|c|}{} & \multicolumn{1}{|c|}{} & \multicolumn{1}{|c|}{} & 
		\multicolumn{1}{|c|}{mAP} &
		\multicolumn{1}{|c|}{NDS} &
		\multicolumn{1}{|c|}{(M)}  &
		\multicolumn{1}{|c|}{(G)}  &
		\multicolumn{1}{|c|}{(FPS)}   \\
		\hline
		BEVFusion~\cite{ICRA2022BEVFusion-MIT}   & Swin-T               & VoxelNet	        & 256$\times$704  & (0.075,0.075,0.2)  & 0.6 & 
		68.5 & 71.4  &  40.8  & 317.0  &  5.73  \\ \hline
		
		EA-LSS~\cite{arXiv2023EA-LSS}	              & Swin-T                & VoxelNet           & 256$\times$704  & (0.075,0.075,0.2)  & 0.6  &  
		69.4 & 71.8  &  41.7  &  336.8  &  5.55   \\ \hline
		
		
		M3Net~\cite{AAAI2025M3Net}	              & Swin-T                & VoxelNet	        & 256$\times$704  & (0.075,0.075,0.2)  &   0.6 &  
		69.0 & 72.4  &  54.5  &  954.2  &  3.49   	\\ \hline
		
		SimpleBEV~\cite{arXiv2024SimpleBEV}	       & ConvXt-T       & SECOND	           & 256$\times$704  & (0.075,0.075,0.2)  &  0.3 & 
		71.4 & 73.5  &  -  &  - &  -	\\ \hline
		
		ContrastAlign~\cite{arXiv2025ContrastAlign}	  & Swin-T                & TransFusion-L	& 256$\times$704  & (0.075,0.075,0.2)  &    0.6   & 
		71.5 & 73.7  &  -  &  -  &  -  	\\ \hline
		
		GraphBEV~\cite{ECCV2025GraphBEV}           & Swin-T                & SECOND	            & 256$\times$704   & (0.075,0.075,0.2)   &      0.6     &  
		70.1 & 72.9  &  41.4  &  316.7   &  1.21	\\ \hline 
		
		MambaFusion~\cite{ICCV2025MambaFusion}	    & VMamba             & LION	                  & 256$\times$704    &       (0.3,0.3,0.25)    &     0.6   & 
		72.7 & 75.0  &  33.6  &  454.3  &  5.57      	\\ \hline
		
		BEVFusion~\cite{NeurIPS2022BEVFusion-liang}		    & Dual-Swin-T & VoxelNet	          & 448$\times$800  & (0.075,0.075,0.2)  &  0.6 & 
		67.9 & 71.0  &  90.1  &  1617.4  &  0.80	\\ \hline
		
		BEVFusion4D~\cite{arXiv2023BEVfusion4D}	    & Dual-Swin-T  & VoxelNet	        & 448$\times$800  & (0.075,0.075,0.2)  &  0.6 &  
		72.0 & 73.5  &  -  &  -  &  -  	\\ \hline
		
		GAFusion~\cite{CVPR2024GAFusion}	        & Swin-T                & VoxelNet	          & 448$\times$800  & (0.075,0.075,0.2)  &   0.6    &  
		72.1 & 73.5  &  -  &  -  &  -	\\ \hline
		
		MV2DFusion~\cite{PAMI2026MV2DFusion}	        & ConvNeXt-L  &  FSDv2	 & 640$\times$1600  & (0.2,0.2,0.2)  &   -    &  
		73.9 & 75.4  &  301.9  &  5365.5  &  0.63	\\ \hline
		
		
		
		
		\multirow{2}{*}{PHAME}    &  \multirow{2}{*}{Swin-T}    &  \multirow{2}{*}{VoxelNet}    &   \multirow{2}{*}{\bf{256$\times$704}}   & \multirow{2}{*}{\bf{(0.1,0.1,0.2)}}   &  \multirow{2}{*}{ \bf{0.8}}     &  72.0
		&   72.7    &  71.2  &  487.1  &  4.92  \\  
		\cline{7-11}
		\multicolumn{1}{|c|}{}  &  \multicolumn{1}{|c|}{}   &  \multicolumn{1}{|c|}{}   &  \multicolumn{1}{|c|}{}  &  \multicolumn{1}{|c|}{}  &  \multicolumn{1}{|c|}{}   &  \multicolumn{1}{|c|}{\bf{73.0}}   &  \multicolumn{1}{|c|}{\bf{73.6}}  &  \multicolumn{1}{|c|}{78.2}   &  \multicolumn{1}{|c|}{510.2}   &  \multicolumn{1}{|c|}{4.13}    \\ \hline  
		
		\multirow{2}{*}{PHAME}    &  \multirow{2}{*}{Swin-T}    &  \multirow{2}{*}{LION}    &   \multirow{2}{*}{\bf{256$\times$704}}   & \multirow{2}{*}{\bf{(0.3,0.3,0.25)}}   &  \multirow{2}{*}{ \bf{0.8}}     &  74.3
		&   75.2    &  84.5  &  816.0  &  3.39   \\    
		\cline{7-11}
		\multicolumn{1}{|c|}{}  &  \multicolumn{1}{|c|}{}   &  \multicolumn{1}{|c|}{}   &  \multicolumn{1}{|c|}{}  &  \multicolumn{1}{|c|}{}  &  \multicolumn{1}{|c|}{}   &  \multicolumn{1}{|c|}{\bf{75.5}}   &  \multicolumn{1}{|c|}{\bf{76.1}}  &  \multicolumn{1}{|c|}{91.5}   &  \multicolumn{1}{|c|}{831.8}   &  \multicolumn{1}{|c|}{3.02}    \\ \hline  

	\end{tabular}
\end{table*}

\subsection{Task-Level Refinement}
\begin{figure}[h] 
	\centering
	\includegraphics[width=0.45\textwidth]{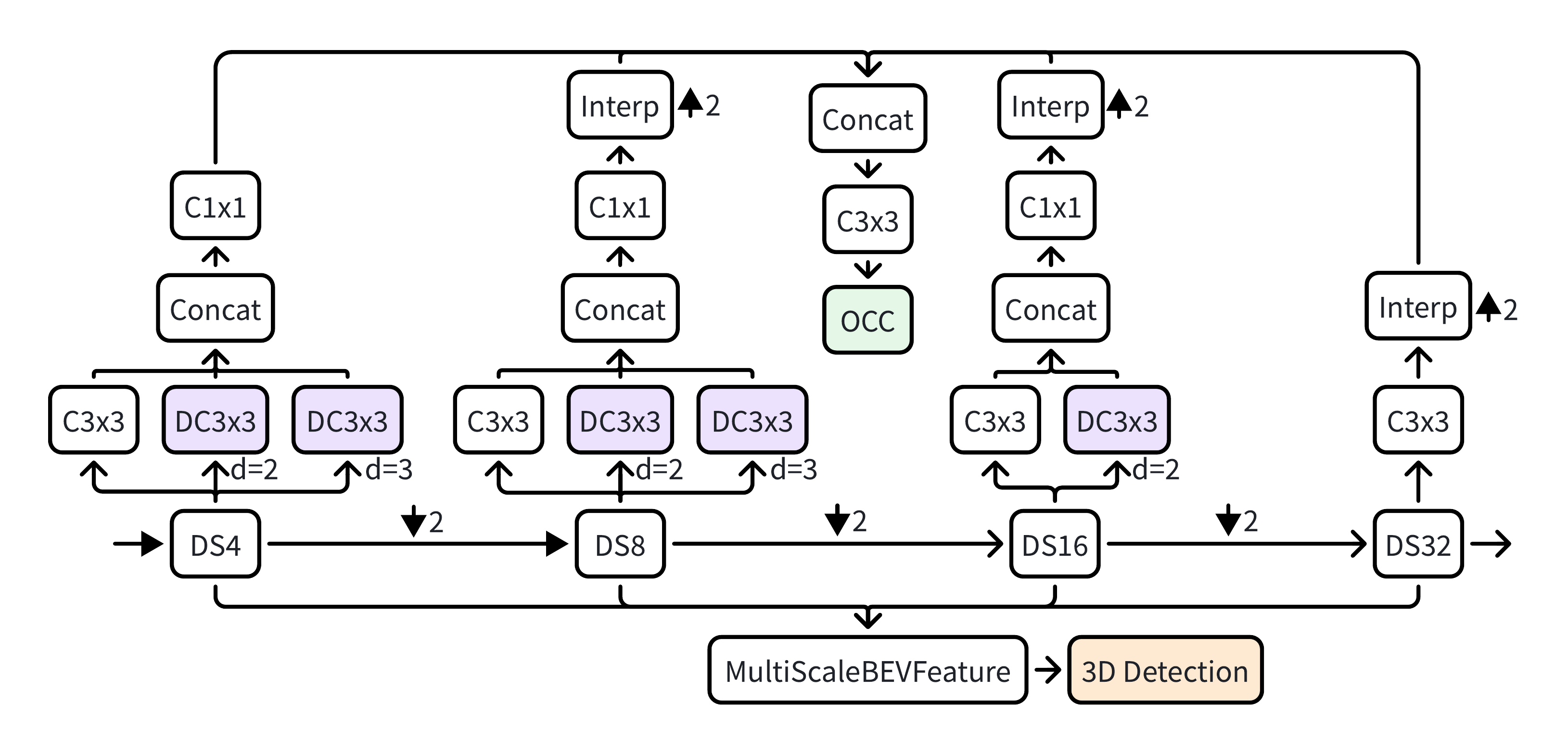} 
	\caption{Inter-Task Feature Disentanglement Module (Detection \& OCC).
		DC3×3: 3×3 dilated convolution with dilation rates d=2, 3.
		DS4/DS8/DS16/DS32: 4 feature maps at downsampling scales 4, 8, 16, 32. See Fig.~\ref{fig:mshmmfm} for remaining modules.}
	\label{fig:feature_decoupling}
\end{figure}

\textbf{Multi-task Architecture.}
Built upon spatiotemporally fused multimodal BEV representations, a multi-task framework for joint 3D detection and OCC prediction is constructed to support sparse and dense perception. To reconcile task-specific BEV resolution and range requirements under computational constraints, vision–LiDAR BEV features are first spatially aligned. As shown in Fig.~\ref{fig:framework}, visual BEV features are initially projected at 2× LiDAR BEV resolution and matched via 2× downsampling. Fused multi-scale multimodal features are processed by the dedicated Inter-Task Feature Disentanglement Module (Fig.~\ref{fig:feature_decoupling}), which builds dual-task branches from shared multi-scale features: since OCC relies on context to infer local occupancy grid properties, multi-rate dilated convolutions enlarge the receptive field and generate OCC-specific features via multi-scale fusion, while shared features are fed to the 3D detector. This design deepens feature transformation from shared features to each task head, providing buffer for task-specific transformation demands and mitigating potential inter-task feature conflicts. The resulting OCC-specific multimodal features are upsampled 2× to match OCC output resolution, combined with raw visual BEV features and cropped to the OCC prediction range. To limit computational cost and ensure deployability, all module units adopt a lightweight design with minimal channels.


\begin{figure}[h] 
 	\centering
 	\includegraphics[width=0.45\textwidth]{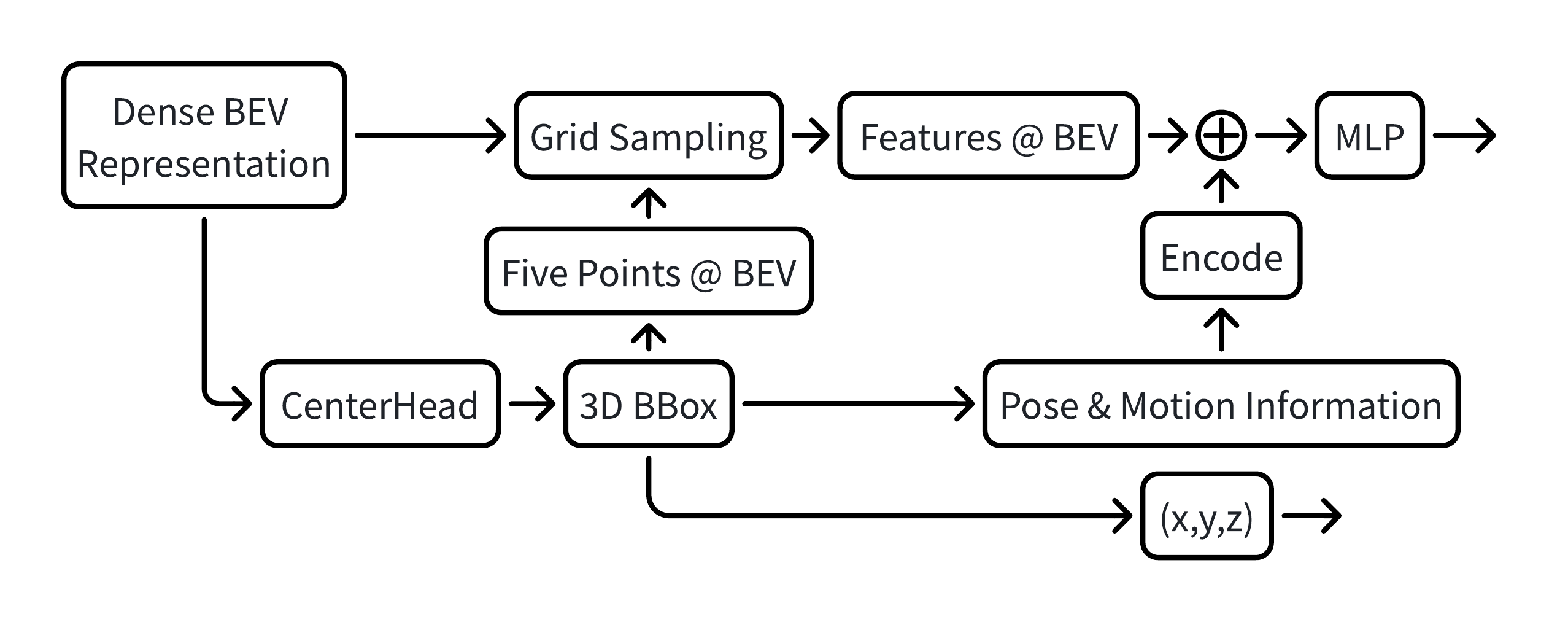} 
 	\caption{Object Query Generation Pipeline.}
 	\label{fig:query_generator}
 \end{figure}

 \textbf{Two-stage 3D Object Detection.}
 A two-stage 3D detector is built upon spatiotemporal multimodal representations, using CenterHead from CenterPoint~\cite{CVPR2021CenterPoint} to generate initial proposals. Historical second-stage predictions are warped to the current frame and combined with first-stage outputs to form the final proposal set. A denoising strategy following~\cite{PAMI2026MV2DFusion} is incorporated to stabilize training. Given these proposals, object queries are constructed via grid sampling over first-stage detector input features. The object query construction pipeline is visualized in Fig.~\ref{fig:query_generator}.
 

Bilinear-interpolated grid sampling extracts features at five predefined BEV-projected points per 3D bounding box. Sampled features are aggregated via average pooling, then fused with encoded object pose (center coordinates, vertex-to-center offsets, orientation) and motion (velocity) information. Fused features are fed into an MLP to generate instance-level representations. In MHMF, multi-scale deformable cross-attention aggregates multi-scale features around proposal centers, with sampling coordinates refined by predicted object locations during hierarchical decoding.

 \textbf{OCC Prediction.}
The OCC prediction head from ALOcc~\cite{ICCV2025ALOcc} is employed to generate OCC predictions from dense fused BEV representations aligned with the output range and resolution of the OCC branch. To constrain computational cost while ensuring on-board deployability and cross-platform portability across automotive platforms, the model is constructed exclusively with 2D convolutions to produce 3D OCC predictions.
 
\subsection{Training Objective}
To jointly optimize 3D object detection and OCC prediction, the overall training objective is
 \begin{equation} \small
 	\mathcal{L} = \lambda_{1}\mathcal{L}_{\mathrm{det}} + \lambda_{2}\mathcal{L}_{\mathrm{occ}} + \lambda_{3}\mathcal{L}_{\mathrm{dep}} + \lambda_{4}\mathcal{L}_{\mathrm{aux}}^{\mathrm{seg}} + \lambda_{5}\mathcal{L}_{\mathrm{aux}}^{\mathrm{det}}
 	\label{equ:total_loss}
 \end{equation}
where \(\mathcal{L}_{\mathrm{det}}\), \(\mathcal{L}_{\mathrm{occ}}\), and \(\mathcal{L}_{\mathrm{dep}}\) denote 3D detection, OCC prediction and depth estimation losses respectively; \(\mathcal{L}_{\mathrm{det}}\) comprises first- and second-stage detection losses; \(\mathcal{L}_{\mathrm{aux}}^{\mathrm{seg}}\) and \(\mathcal{L}_{\mathrm{aux}}^{\mathrm{det}}\) are auxiliary image semantic segmentation and 3D detection losses respectively. OCC and depth estimation loss formulations follow those in ALOcc~\cite{ICCV2025ALOcc}, and \(\lambda_1\)–\(\lambda_5\) are the corresponding weighting coefficients.

\section{Experiments}
\label{sec:experiments}



\subsection{Experimental Setup}

\textbf{Datasets.}
nuScenes~\cite{CVPR2020NuScenes} is a large-scale multimodal autonomous driving benchmark with six surround-view cameras, a 32-beam rooftop LiDAR and five mmWave radars. It contains 1000 $\sim$20 s driving scenes with 2 Hz annotated keyframes ($\sim$40 per scene), spanning diverse environments and weather conditions, and is split into 700 training, 150 validation and 150 test scenes. Extended OCC3D-nuScenes~\cite{NeurIPS2023OCC3D} annotations support 3D detection, point cloud segmentation and OCC prediction, fitting multimodal multi-task perception studies.


\begin{table}[ht] \footnotesize
	\caption{OCC prediction performance on OCC3D-nuScenes. All models are trained with the camera-visible mask. In the LiDAR backbone column, “-” denotes vision-only input and “Depth” LiDAR-assisted perspective-to-BEV projection. Spa. Enc. and Hei. Enc. denote Sparse Encoder and LiDAR Height Encoding, respectively. * marks values averaged over 8 dynamic categories.}
	\label{tab:occ_results_with_mask}
	\setlength{\tabcolsep}{3pt}
	\centering 							
	\begin{threeparttable}
		\begin{tabular}{c c c c c c c} 			
			\hline\hline						
			Method  &  Image B. & LiDAR B. & Image Size & mIoU\_{D} & mIoU  \\
			\hline 								
			COTR~\cite{CVPR2024COTR}                  &  R50  &  - & 256$\times$704   &   38.6    & 44.5       \\   \hline
			ViewFormer~\cite{ECCV2024Viewformer}      & R50  &  -  & 256$\times$704   &   35.0    & 41.9        \\  \hline
			FDR-Occ~\cite{ECCV2026FDR-Occ}   &  R50  &  -  &  256$\times$704  &  36.4*   & 42.2   \\ \hline
			
			SDGOcc~\cite{CVPR2025SDGOCC}       &  R50  &  SPVCNN & 256$\times$704   &   47.7    &   51.7      \\  \hline
			EFFOcc~\cite{IROS2025EffOCC}           & R50  &  SECOND & 256$\times$704   &   50.1    &   52.8      \\  \hline
			
			DAOcc~\cite{TCSVT2025Daocc}  &  R50  &  Spa. Enc.   &   256$\times$704  &  52.8*  &  54.3  \\ \hline
			HiPR~\cite{arXiv2026HiPR}  &  R50  &  Hei. Enc.  &  256$\times$704   &   51.7*  &  54.7   \\ \hline
			
			EFFOcc~\cite{IROS2025EffOCC}               & Swin-B  &  SECOND & 512$\times$1408   &   50.7   &   54.1      \\  \hline
			FusionOcc~\cite{ACMMM2024FusionOCC}         &  Swin-B  & VoxelNet & 512$\times$1408   &   53.1   &   56.6      \\  \hline
			
			
			OccFusion~\cite{TIV2024OCCFusion}   & R101  &  VoxelNet & 900$\times$1600   &   45.3   &   46.8      \\  \hline

			ALOcc-2D~\cite{ICCV2025ALOcc}        &  R50  & Depth & 256$\times$704   &   50.3    &   53.5       \\  \hline
			ALOcc-2D~\cite{ICCV2025ALOcc}        &  Intern-T  &  Depth	& 256$\times$704	&	52.0	&	54.9   \\  \hline
			\textbf{PHAME}     &  Swin-T  &  VoxelNet  &  256$\times$704   &   \textbf{58.6}    &   \bf{58.2}          \\  \hline
			\textbf{PHAME}     &  Swin-T  &  LION  &  256$\times$704   &   \textbf{59.5}    &    \textbf{59.2}          \\  \hline
			
			\hline 								
		\end{tabular}
	\end{threeparttable}
\end{table}
\begin{table*}[ht] \footnotesize
	\caption{Ablation results on the nuScenes validation set. All models are trained without camera-visibility masks. Abbreviations: AVLDF: Adaptive Vision–LiDAR Depth Fusion; TRWA: Temporal Receptive Window Alignment; MHMF: Multi-Scale Hierarchical Multimodal Fusion; PAGWSA: Polar Adaptive Gaussian-Weighted Sampling and Aggregation; Disent.: Inter-Task Feature Disentanglement; OOSD: One-stage-only detection; WTSD: Two-stage detection; WOP: OCC prediction enabled.}
	\label{tab:Ablation_study}
	\setlength{\tabcolsep}{5pt}
	\centering 							
	\begin{tabular}{c c c c c c c c c c c c c c c} 			
		\hline						
		\multicolumn{1}{|c|}{\multirow{2}{*}{ID}} &
		\multicolumn{1}{c}{\multirow{2}{*}{AVLDF}} &
		\multicolumn{1}{c}{\multirow{2}{*}{TRWA}} &
		\multicolumn{1}{c}{\multirow{2}{*}{MHMF}} &
		\multicolumn{1}{c}{\multirow{2}{*}{PAGWSA}} &
		\multicolumn{1}{c}{\multirow{2}{*}{Disent.}} &
		\multicolumn{1}{c}{\multirow{2}{*}{OOSD}} &
		\multicolumn{1}{c}{\multirow{2}{*}{WTSD}} &
		\multicolumn{1}{c}{\multirow{2}{*}{WOP}} &
		\multicolumn{2}{|c}{One Stage Det.} &
		\multicolumn{2}{|c}{Two Stage Det.} &
		\multicolumn{2}{|c|}{OCC} \\
		\cline{10-15}
		\multicolumn{1}{|c}{} &  \multicolumn{1}{|c}{} & \multicolumn{1}{c}{} & \multicolumn{1}{c}{} & \multicolumn{1}{c}{} & \multicolumn{1}{c}{} & \multicolumn{1}{c}{} &  \multicolumn{1}{c}{}  &  \multicolumn{1}{c}{}  &
		\multicolumn{1}{|c}{mAP} & \multicolumn{1}{|c}{NDS} & 
		\multicolumn{1}{|c}{mAP} & \multicolumn{1}{|c}{NDS} &
		\multicolumn{1}{|c}{mIoU} &
		\multicolumn{1}{|c|}{RayIoU}    \\ 
		\hline 								
		\multicolumn{1}{|c|}{a}  &   \(\checkmark\)  &      &
		&   & \(\checkmark\)  &  \(\checkmark\)  &       &  \(\checkmark\)   &   
		\multicolumn{1}{|c|}{68.8}  &  \multicolumn{1}{|c|}{69.9}   & 
		\multicolumn{1}{|c|}{-}  &  \multicolumn{1}{|c|}{-}   & 
		\multicolumn{1}{|c|}{49.5}   &  \multicolumn{1}{|c|}{47.6}   \\  \hline
		
		\multicolumn{1}{|c|}{b}  &  \(\checkmark\)  &  \(\checkmark\)   &   
		&   &  \(\checkmark\)   &  \(\checkmark\)  &    &  \(\checkmark\)   &   
		\multicolumn{1}{|c|}{69.2}  &  \multicolumn{1}{|c|}{69.2}   & 
		\multicolumn{1}{|c|}{-}  &  \multicolumn{1}{|c|}{-}   & 
		\multicolumn{1}{|c|}{49.5}  &  \multicolumn{1}{|c|}{48.3}  \\  \hline
		
		\multicolumn{1}{|c|}{c}  &  \(\checkmark\)  &  \(\checkmark\)   &   
		\(\checkmark\)   &   & \(\checkmark\)   &  \(\checkmark\)  &  
		\(\checkmark\)   &  \(\checkmark\)   &   
		\multicolumn{1}{|c|}{71.5}  &  \multicolumn{1}{|c|}{72.3}   & 
		\multicolumn{1}{|c|}{72.7}  &  \multicolumn{1}{|c|}{73.4}   & 
		\multicolumn{1}{|c|}{49.5}  &  \multicolumn{1}{|c|}{48.8}    \\  \hline
		
		
		
		\multicolumn{1}{|c|}{d}  &       &   \(\checkmark\)   &
		\(\checkmark\)   &   \(\checkmark\)  &  \(\checkmark\)  & 
		\(\checkmark\)  & \(\checkmark\)   &  \(\checkmark\)   &   
		\multicolumn{1}{|c|}{71.0}  &  \multicolumn{1}{|c|}{72.3}   & 
		\multicolumn{1}{|c|}{72.6}  &  \multicolumn{1}{|c|}{73.4}   & 
		\multicolumn{1}{|c|}{48.9}  &  \multicolumn{1}{|c|}{47.7}   \\  \hline
		
		\multicolumn{1}{|c|}{e}  &  \(\checkmark\)  &       & 
		\(\checkmark\)  &   \(\checkmark\)  &  \(\checkmark\) &  
		\(\checkmark\)  &    \(\checkmark\)   &  \(\checkmark\) &
		\multicolumn{1}{|c|}{69.9}  &  \multicolumn{1}{|c|}{71.8}  &
		\multicolumn{1}{|c|}{72.2}  &  \multicolumn{1}{|c|}{73.2}   &
		\multicolumn{1}{|c|}{49.1}  &  \multicolumn{1}{|c|}{47.8}    \\  \hline
		
		\multicolumn{1}{|c|}{f}  &  \(\checkmark\)  &   \(\checkmark\)   &
		\(\checkmark\)   &   \(\checkmark\)  &  \(\checkmark\) & 
		\(\checkmark\)  &       &       &   
		\multicolumn{1}{|c|}{70.8}  &  \multicolumn{1}{|c|}{71.7}   & 
		\multicolumn{1}{|c|}{-}  &  \multicolumn{1}{|c|}{-}   & 
		\multicolumn{1}{|c|}{-}  &  \multicolumn{1}{|c|}{-}  \\  \hline
		
		\multicolumn{1}{|c|}{g}  &  \(\checkmark\)  &  \(\checkmark\)   &   
		\(\checkmark\)   &     \(\checkmark\)  &  \(\checkmark\)   &
		\(\checkmark\)  &   \(\checkmark\)   &     &   
		\multicolumn{1}{|c|}{71.2}  &  \multicolumn{1}{|c|}{71.9}   & 
		\multicolumn{1}{|c|}{72.1}  &  \multicolumn{1}{|c|}{72.9}   & 
		\multicolumn{1}{|c|}{-}  &  \multicolumn{1}{|c|}{-}  \\  \hline
		
		\multicolumn{1}{|c|}{h}  &  \(\checkmark\)  &  \(\checkmark\)   &   
		\(\checkmark\)   &     \(\checkmark\)  &  \(\checkmark\)   & 
		\(\checkmark\)  &      &    \(\checkmark\)   &   
		\multicolumn{1}{|c|}{71.4}  &  \multicolumn{1}{|c|}{72.1}   & 
		\multicolumn{1}{|c|}{-}  &  \multicolumn{1}{|c|}{-}   & 
		\multicolumn{1}{|c|}{50.2}  &  \multicolumn{1}{|c|}{50.2}   \\  \hline
		
		\multicolumn{1}{|c|}{i}  &  \(\checkmark\)  &   \(\checkmark\)   &
		\(\checkmark\)   &   \(\checkmark\)  & \(\checkmark\)   &       &      &  \(\checkmark\)   &   
		\multicolumn{1}{|c|}{-}  &  \multicolumn{1}{|c|}{-}   & 
		\multicolumn{1}{|c|}{-}  &  \multicolumn{1}{|c|}{-}   & 
		\multicolumn{1}{|c|}{50.6}  &  \multicolumn{1}{|c|}{51.2}   \\  \hline
		
		\multicolumn{1}{|c|}{j} &  \(\checkmark\)  &   \(\checkmark\)   &
		\(\checkmark\)   &   \(\checkmark\)  &    & 
		&     &  \(\checkmark\)   &   
		\multicolumn{1}{|c|}{-}  &  \multicolumn{1}{|c|}{-}   & 
		\multicolumn{1}{|c|}{-}  &  \multicolumn{1}{|c|}{-}   & 
		\multicolumn{1}{|c|}{49.0}  &  \multicolumn{1}{|c|}{50.1}   \\  \hline
		
		\multicolumn{1}{|c|}{k} &  \(\checkmark\)  &   \(\checkmark\)   &
		\(\checkmark\)   &   \(\checkmark\)  &    & 
		\(\checkmark\)  &  \(\checkmark\)  &  \(\checkmark\)   &   
		\multicolumn{1}{|c|}{71.2}  &  \multicolumn{1}{|c|}{72.2}   & 
		\multicolumn{1}{|c|}{72.4}  &  \multicolumn{1}{|c|}{73.2}   & 
		\multicolumn{1}{|c|}{45.1}  &  \multicolumn{1}{|c|}{45.8}   \\  \hline
		
		\multicolumn{1}{|c|}{l} &  \(\checkmark\)  &   \(\checkmark\)   &
		\(\checkmark\)   &   \(\checkmark\)   &  \(\checkmark\)  & \(\checkmark\)   &  \(\checkmark\)   &   \(\checkmark\)   &   
		\multicolumn{1}{|c|}{72.0}  &  \multicolumn{1}{|c|}{72.7}   & 
		\multicolumn{1}{|c|}{73.0}  &  \multicolumn{1}{|c|}{73.6}   & 
		\multicolumn{1}{|c|}{49.4}  &  \multicolumn{1}{|c|}{49.3}   \\  \hline
		
		\hline 								
	\end{tabular}
\end{table*}

\textbf{Implementation Details.}
Built on the ALOcc~\cite{ICCV2025ALOcc} codebase, we adopt BEVFusion~\cite{ICRA2022BEVFusion-MIT} protocol for fair comparison. Image features are extracted by Swin-T (\(256\times704\)) with BEVFusion’s NuImages pre-trained weights, with multi-scale outputs aligned at 16× downsampling for efficiency. BEV grids are initialized at 0.4 m resolution (matching nuScenes OCC labels) and downsampled to 0.8 m. Previous-frame visual BEV features are temporally aggregated, fused with multi-sweep VoxelNet-encoded LiDAR features (\(0.1\times0.1\times0.2\) m voxels), and aligned to 0.8 m for spatial consistency. To align detection and OCC ground-truth and evaluation ranges, the valid LiDAR range is ±54.4 m along X/Y axes (forward/backward, left/right) and -5.0 to 5.4 m along the Z-axis. Training uses AdamW with cosine annealing: initial LR \(0.8\times10^{-3}\), weight decay \(1\times10^{-3}\), image backbone LR \(1\times10^{-4}\). Loss weights \(\lambda_{1}\)–\(\lambda_{5}\) (Eq.~\eqref{equ:total_loss}) are 1.0, 5.0, 5.0, 0.1, 0.1. No CBGS~\cite{arXiv2019CBGS} or additional augmentation is applied; only standard data augmentation schemes (scaling, flipping, rotation) are used for image and BEV feature maps. Following ALOcc’s epoch setup, we train 24 epochs on 4 NVIDIA H20 GPUs (per-GPU batch size 5), selecting the best checkpoint via the detection-prioritized principle for testing and analysis.

\subsection{Comparison with Existing Methods}
We evaluate our jointly trained multi-task model for 3D detection and OCC prediction on nuScenes~\cite{CVPR2020NuScenes}, with OCC labels from OCC3D-nuScenes~\cite{NeurIPS2023OCC3D}. We compare against recent single- and multi-task detection baselines, as well as single- and multi-modal OCC baselines. All variants are selected primarily by detection mAP.


\textbf{Comparisons with 3D Object Detection Baselines.}
We benchmark our jointly trained multi-task model on 3D detection against vanilla BEVFusion~\cite{ICRA2022BEVFusion-MIT} and recent baselines. As shown in Tab.~\ref{tab:det_compare_results}, with comparable/weaker image/LiDAR backbone representational capacity, our model outperforms nearly all recent single- and multi-task baselines in mAP with competitive NDS at \(256\times704\) resolution and coarser LiDAR voxel/BEV grids. MV2DFusion is the only method not surpassed, using a much higher \(640\times1600\) resolution and stronger LiDAR backbone. Our method yields 73.0\% mAP (+4.5 pp) and 73.6\% NDS (+2.2 pp) vs. vanilla BEVFusion; versus matched-backbone M3Net~\cite{AAAI2025M3Net}, it outperforms the baseline by 4.0/1.2 pp mAP/NDS with lower MACs and faster inference. For upper-bound exploration, we follow MambaFusion by replacing only VoxelNet with LION~\cite{NIPS2024LION} (all else fixed). To our knowledge, PHAME achieves state-of-the-art-level performance on the nuScenes validation set (75.5\% mAP / 76.1\% NDS) with competitive inference efficiency.

\textbf{Comparisons with OCC prediction.}
For OCC prediction, we adopt ALOcc’s~\cite{ICCV2025ALOcc} evaluation protocol, reporting results with and without camera-visibility masks. Metrics include mIoU across 17 semantic classes (excluding free) and \(\text{mIoU}_D\) over 8 dynamic classes. As shown in Tab.~\ref{tab:occ_results_with_mask}, with comparable-capacity image and LiDAR backbones at \(256\times704\) resolution, our mask-trained PHAME achieves state-of-the-art (SOTA) against recent baselines. It improves \(\text{mIoU}_D\) by 6.6 pp over ALOcc (ALOcc-2D, Intern-T) and 5.5 pp over higher-resolution (\(512\times1408\)) FusionOcc; replacing the LiDAR backbone with LION~\cite{NIPS2024LION} yields 59.5\% \(\text{mIoU}_D\) and 59.2\% mIoU, with gains concentrated on dynamic categories. As shown in Tab.~\ref{tab:occ_results_without_mask}, even with the weaker VoxelNet backbone, our mask-free model outperforms all competitors in mIoU, with RayIoU only 0.7 pp below HiPR~\cite{arXiv2026HiPR}. With the stronger LION backbone, it surpasses DAOcc~\cite{TCSVT2025Daocc} by 3.3 pp mIoU and 2.5 pp RayIoU and reaches SOTA. Consistent results across both settings confirm LiDAR-augmented methods outperform camera-only models, validating the critical role of structured LiDAR information.

\begin{table}[ht] \footnotesize
	\caption{OCC prediction performance on OCC3D-nuScenes. All models are trained without the camera-visible mask. ``-", ``Depth", Spa. Enc., and Hei. Enc. are defined in Tab.~\ref{tab:occ_results_with_mask}.}
	\label{tab:occ_results_without_mask}
	\setlength{\tabcolsep}{3pt}
	\centering 							
	\begin{threeparttable}
		\begin{tabular}{c c c c c c} 			
			\hline						
			Method  &  Image B.  & LiDAR B. & Image Size & mIoU & RayIoU  \\
			
			\hline 								
			
			OPUS-V2-L~\cite{arXiv2026OPUS-v2}      &  R50  &  -   & 256$\times$704  &  38.6   &  44.0   \\ \hline
			SUGOcc~\cite{arXiv2026SUG-Occ}  &  R50  &  -  &  256$\times$704  &  31.6  &  37.0   \\ \hline
			SuperOcc-L~\cite{arXiv2026SuperOcc}  &  R50  &  -  &  256$\times$704  &  38.1  & 44.0   \\ \hline
			
			DAOcc~\cite{TCSVT2025Daocc}  &  R50  &  Spa. Enc.   &   256$\times$704  &  48.3  &  48.4  \\ \hline
			HiPR~\cite{arXiv2026HiPR}  &  R50  &  Hei. Enc.  &  256$\times$704   &   -  &  50.0   \\ \hline
			
			ALOcc-2D~\cite{ICCV2025ALOcc}   &  R50  &  Depth   & 256$\times$704  &   37.4   &  43.0     \\  \hline
			ALOcc-2D~\cite{ICCV2025ALOcc}   &  Intern-T  & Depth  & 256$\times$704  &   39.1   &  44.9 	  \\  \hline
			\textbf{PHAME}  &  Swin-T  &  VoxelNet   & 256$\times$704  &   \textbf{49.4}   &    \textbf{49.3}     \\   \hline
			\textbf{PHAME}  &  Swin-T  &  LION   & 256$\times$704  &   \textbf{51.6}   &    \textbf{50.9}     \\   \hline
			
			\hline 								
		\end{tabular}
	\end{threeparttable}
\end{table}

\begin{figure*}[!t]
	\centering
	\begin{subfigure}[b]{0.24\textwidth}
		\includegraphics[width=\textwidth]{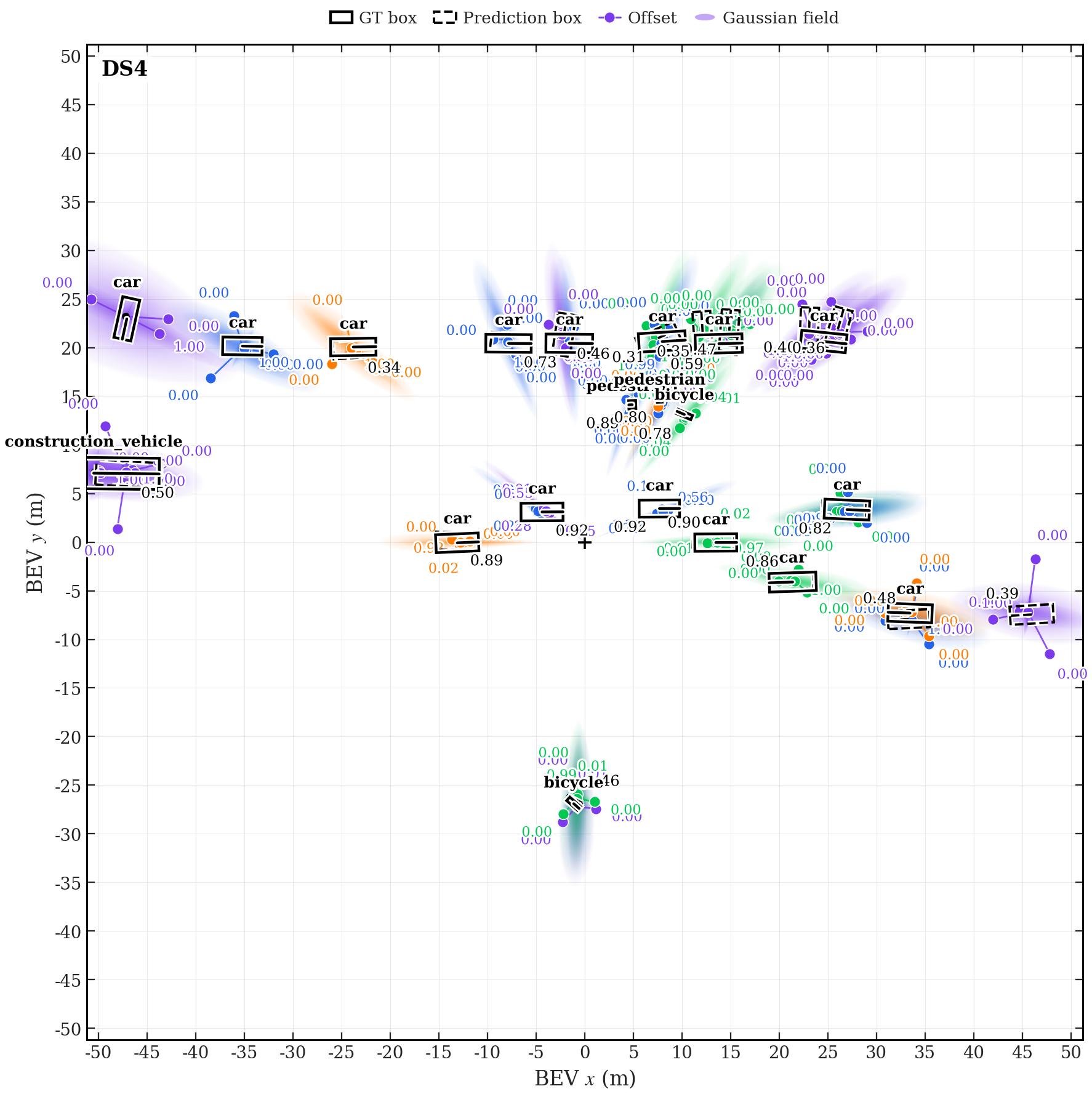}
		\caption{DS4}
		\label{fig:gaussian_ds4}
	\end{subfigure}
	\hfill
	\begin{subfigure}[b]{0.24\textwidth}
		\includegraphics[width=\textwidth]{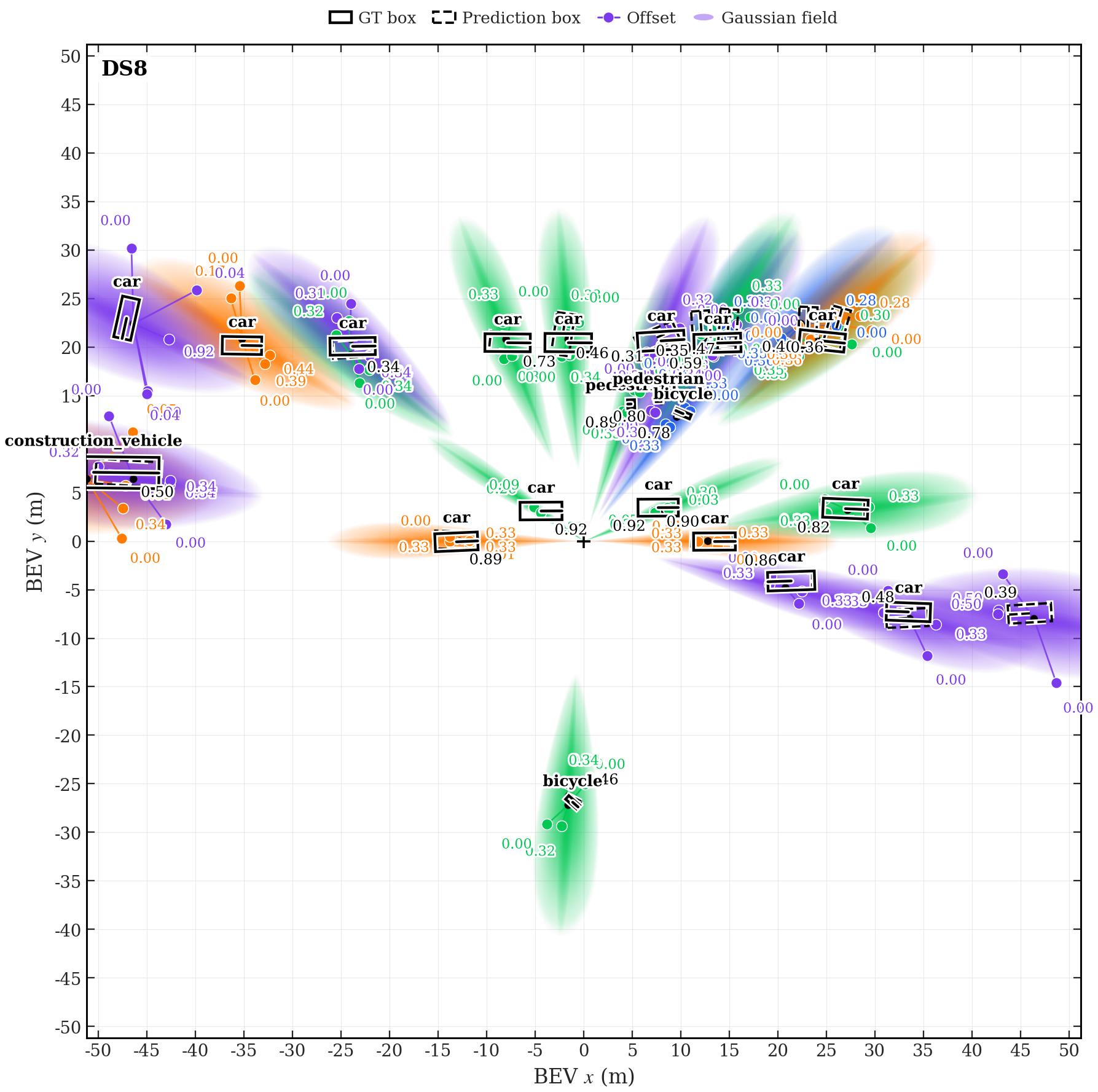}
		\caption{DS8}
		\label{fig:gaussian_ds8}
	\end{subfigure}
	\hfill
	\begin{subfigure}[b]{0.24\textwidth}
		\includegraphics[width=\textwidth]{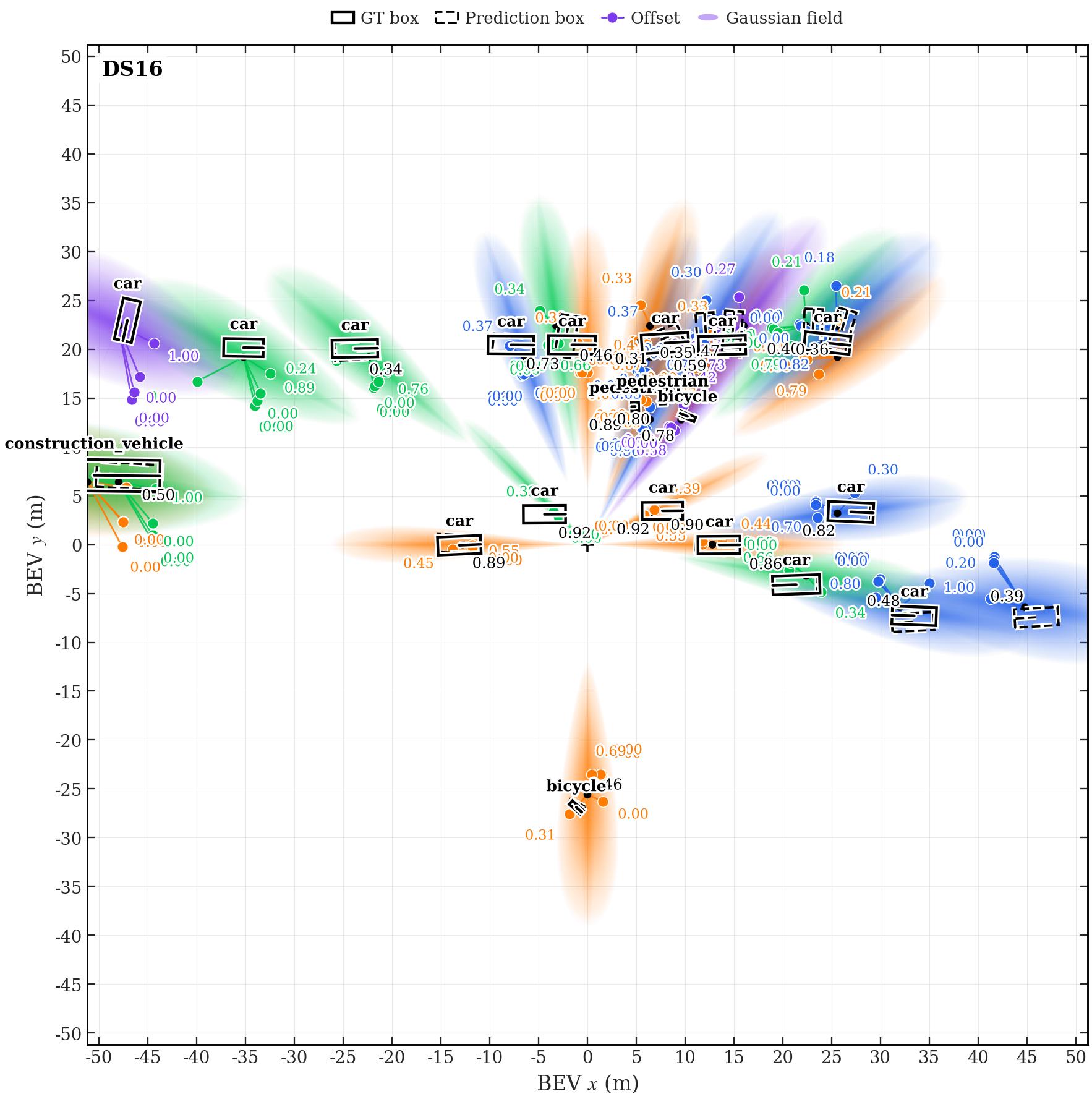}
		\caption{DS16}
		\label{fig:gaussian_ds16}
	\end{subfigure}
	\hfill
	\begin{subfigure}[b]{0.24\textwidth}
		\includegraphics[width=\textwidth]{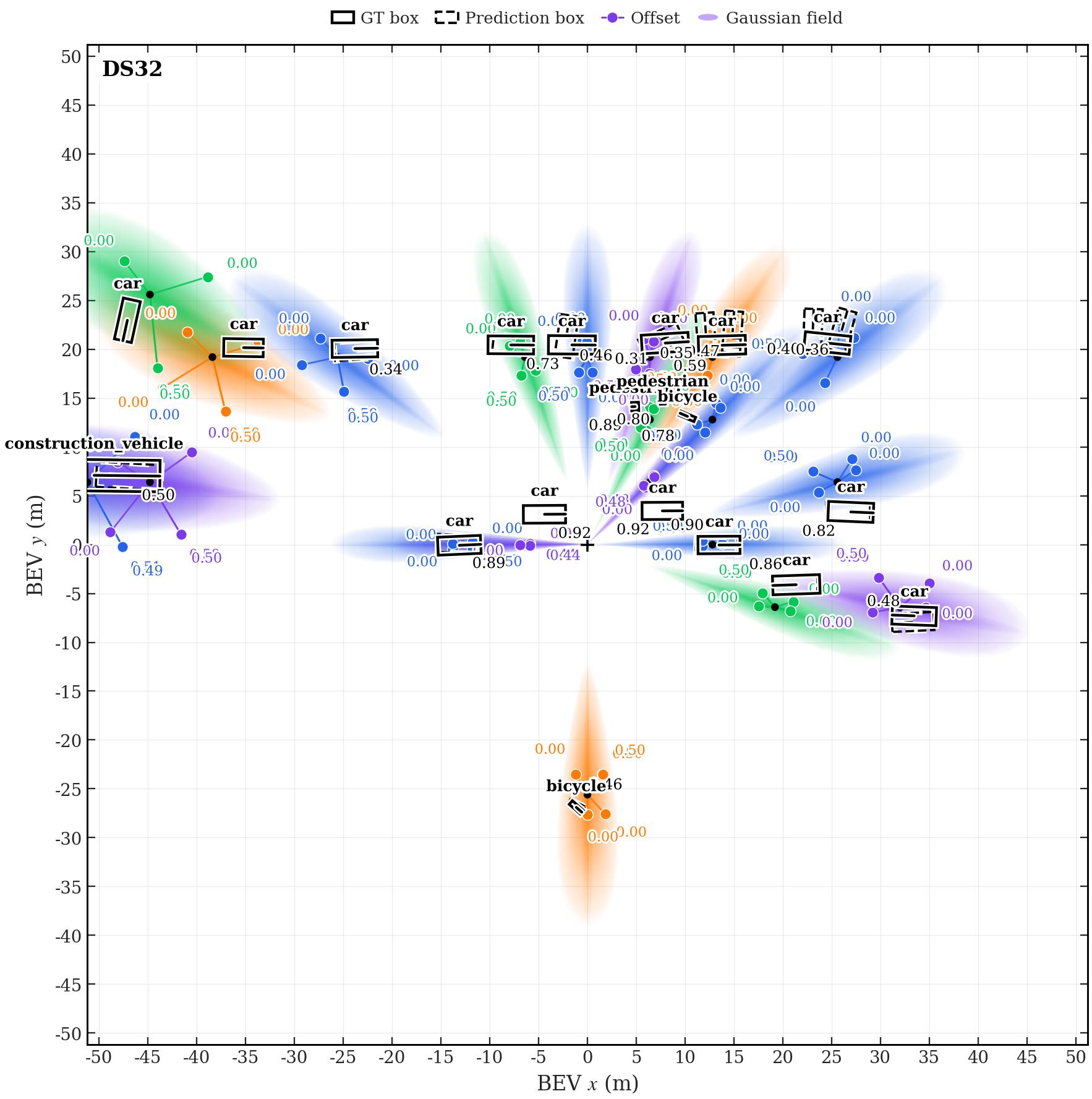}
		\caption{DS32}
		\label{fig:gaussian_ds32}
	\end{subfigure}
	\caption{Visualization of learned polar Gaussian kernels, sampling positions, and weights on multi-scale multimodal feature maps.}
	\label{fig:MSHMMF_visualization}
\end{figure*}

\subsection{Ablation Studies and Analysis}
Ablation studies validate each component’s contribution, with all variants defined in Tab.~\ref{tab:Ablation_study}. Using variant l as the reference: removing AVLDF (d) reduces first- and second-stage mAP/NDS by 1.0/0.4 and 0.4/0.2 pp, respectively; removing TRWA (e) reduces the corresponding metrics by 2.1/0.9 and 0.8/0.4 pp; the MHMF–PAGWSA fusion module (h vs. vanilla BEVFusion baseline b) yields 2.2 pp mAP and 2.9 pp NDS gains; removing PAGWSA (c) reduces first-/second-stage mAP/NDS by 0.5/0.4 and 0.3/0.2 pp, consistent with MHMF-induced partial performance saturation. Two-stage detection (f vs. g, h vs. l) and multi-task training (f vs. h, g vs. l) deliver consistent gains; the architecture holds engineering potential for pruning into a fully-convolutional one-stage variant with anticipated negligible performance drop and competitive onboard deployability.

For OCC prediction under detection-prioritized training: TRWA (e vs. l) yields up to 0.3 pp mIoU and 1.5 pp RayIoU gains; joint training (l) degrades OCC by $>$1 pp mIoU and $\sim$2 pp RayIoU vs. OCC-only (i), driven by nuScenes class imbalance and residual inter-task feature conflicts; under matched no-disentanglement settings, joint training (k) reduces OCC mIoU/RayIoU by 3.9/4.3 pp vs. the OCC-only baseline (j). Disentanglement-free joint training (k) maintains competitive detection but severely degrades OCC; with the proposed disentanglement (l), OCC improves by 4.3/3.5 pp mIoU/RayIoU, paired with 0.8/0.5 (stage 1) and 0.6/0.4 (stage 2) mAP/NDS gains. This confirms the disentanglement module effectively mitigates inter-task conflicts and boosts both tasks, with more prominent OCC improvements. As shown in Tab.~\ref{tab:occ_results_without_mask}, the joint model (l, VoxelNet) achieves 49.4/49.3 mIoU/RayIoU, while the matched-backbone OCC-only variant (i, Tab.~\ref{tab:Ablation_study}) reaches 50.6/51.2, outperforming all baselines including HiPR (50.0 RayIoU).

\subsection{Visualization}
To verify that PAGWSA learns valid Gaussian kernels \((\sigma_r, \sigma_\phi)\), adaptive sampling positions and weights consistent with perspective-to-BEV projection patterns (Fig.~\ref{fig:visual_depth_estimation}), we visualize these distributions, positions and weights across multi-scale feature maps. As shown in Fig.~\ref{fig:MSHMMF_visualization}, object-centered Gaussians align closely with ray-shaped perspective-to-BEV patterns and cover appropriate angular ranges in polar coordinates, confirming they effectively capture radial and angular error margins around objects. The spatial arrangement of sampling points and learned weights further validate our weighted fusion strategy.

\section{Conclusion}

We present a multimodal multi-task BEV framework for joint 3D detection and OCC prediction. The proposed AVLDF module refines visual depth with LiDAR priors and synchronizes vision–LiDAR temporal receptive windows. The PAGWSA-augmented MHMF module performs adaptive cross-modal fusion on synchronized BEV features. We leverage motion-compensated historical outputs to boost two-stage proposal recall and adopt inter-task feature disentanglement to alleviate joint optimization conflicts. Validated on nuScenes and OCC3D-nuScenes, our method achieves state-of-the-art performance on both tasks under joint training. This work provides a feasible paradigm integrating depth correction, temporal alignment, and adaptive sampling for multimodal BEV perception. Building upon learned multimodal fusion representations, we will further investigate its capability to simultaneously support 3D detection, OCC prediction, and online vector mapping for reliable closed-loop end-to-end planning.



\section*{Acknowledgements}
AI-assisted tools are used in this work: Claude for code implementation acceleration, correctness verification and bug detection; Doubao for grammar checks, expression polishing and paragraph compression. During the final revision of this manuscript, we used WorkBuddy to assist with proofreading and linguistic polishing of the full text.

{
    \small
    \bibliographystyle{ieeenat_fullname}
    \bibliography{main}
}


\end{document}